\documentclass[letterpaper]{article} % DO NOT CHANGE THIS
\usepackage[]{aaai2027}  % DO NOT CHANGE THIS
\usepackage[hyphens]{url}  % DO NOT CHANGE THIS
\usepackage{graphicx} % DO NOT CHANGE THIS
\usepackage{natbib}  % DO NOT CHANGE THIS AND DO NOT ADD ANY OPTIONS TO IT
\usepackage{caption} % DO NOT CHANGE THIS AND DO NOT ADD ANY OPTIONS TO IT
\newcommand{\hide}[1]{}

\newcommand{\vartwo}[2]{#1_{#2}}

\newcommand{\initial}{s_{0}}
\newcommand{\goal}{s_{*}}

\newcommand{\s}{s}
\newcommand{\ps}{ps}
\newcommand{\act}{o}

\newcommand{\basicvars}{\vartwo{V}{b}}
\newcommand{\derivedvars}{\vartwo{V}{d}}

\newcommand{\variablesdef}{V = \basicvars \: \dot{\cup} \: \derivedvars}

\newcommand{\sys}{$\textit{PR2}\chi$\xspace}

\newcommand{\prog}{Prog(\s, o, out)}
\newcommand{\regr}{Regr(\phi, \act, out)}
\newcommand{\regrapp}{Regr'(\phi, \act, out)}
\newcommand{\regrapptwo}{r(s_{c}, \act, out, ps)}

\newcommand{\fondx}{$FOND$-$\chi$}

\newcommand{\variableSet}{V}

\newcommand{\basicVariableSet}{V_{b}}
\newcommand{\derivedVariableSet}{V_{d}}

\newcommand{\operator}{o}

\usepackage{algorithm}
\usepackage{xspace}
\usepackage{amsmath}
\usepackage{amsthm}
\usepackage{multicol}
\usepackage{multirow}
\usepackage{booktabs}
\usepackage{algpseudocode}
\newtheorem{theorem}{Theorem}[section]
\theoremstyle{definition}
\newtheorem{definition}[theorem]{Definition}
\usepackage[switch]{lineno}
\usepackage[font=small,skip=4pt]{caption}
\usepackage[textsize=scriptsize,textwidth=1cm]{todonotes}
\usepackage{subcaption}
\usetikzlibrary{positioning, arrows.meta, calc}

\usepackage{newfloat}
\usepackage{listings}
\DeclareCaptionStyle{ruled}{labelfont=normalfont,labelsep=colon,strut=off} % DO NOT CHANGE THIS
\floatstyle{ruled}
\newfloat{listing}{tb}{lst}{}
\floatname{listing}{Listing}

\usepackage{booktabs}

\title{Non-Deterministic Planning with Axioms}
\author{
    Connor Little,
    Christian Muise
}
\affiliations{%
$\lbrace$ connor.little, christian.muise $\rbrace$ @queensu.ca \\
  Queen's University\\
  Kingston ON, Canada
}

\begin{document}

\maketitle

\begin{abstract}
%Automated planning is a powerful framework for modelling and solving planning problems.
    Many extensions to modelling automated planning problems have been developed to help researchers solve more complex and expressive problems. Two such extensions are the introduction of non-determinism and derived variables (axioms). We further introduce \textit{\sys}, a new planner capable of handling both of these extensions. We introduce a suite of 7 novel benchmarks that involve both non-determinism and axioms based on combinatorial games and modifications of existing benchmarks to help test our implementation and compare \sys with other planners capable of handling the same formalism: Paladinus and MyND.
    %
    %Our approach solves $N$ percent of the problems in our benchmark, compared to $N_{2}$ percent that other major planners solve.
    Our planner outperforms the others across most domains, with notable exceptions where \sys fails.
    Additionally, we motivate the need for these problems by showing that equivalent domains without axioms yield far poorer performance across the board, with exceptions where axioms are used as one-to-one replacements.
    %in $X\%$ slower solutions, $Y\%$ worse coverage, and a $Z\%$ increase in domain size.
\end{abstract}

% \noindent If you want to add links to the paper's code, dataset(s), and extended version or similar this is the place to add them, within a \emph{links} environment:
% \begin{quote}%
% \begin{scriptsize}\begin{verbatim}
\begin{links}
  \link{Code}{mulab.ai}
  \link{Datasets}{https://github.com/connoralittle/Fond-Axiom-Domains}
  \link{Extended version}{TBD}
\end{links}
% \end{verbatim}\end{scriptsize}
% \end{quote}
% \noindent Make sure that you do not de-anonymize yourself with these links.

% \cl{Sections 1, 2, 3, 4, 5, 6, and 7 are ready for review}
\section{Introduction}

Several formalisms for automated planning have been developed to help users create these domains by allowing different properties to be represented. Some formalisms include partial observability for when knowledge of the complete state is untenable, numeric fluents for algebraic computation during planning, and conditional effects to provide greater control. Each new extension allows for more accurate, more expressive, and representative domains to be created.

Two powerful extensions to planning are non-determinism and axioms. Non-determinism allows actions to have multiple effects that may be observed during execution, thereby modelling qualitative uncertainty. Axioms allow for some state features to be derived: axioms allow for additional variables to be computed separately from action effects. These variables give benefits that cannot be efficiently compiled away \cite{Thiébaux_Hoffmann_Nebel_2005}.

While classical planning with axioms is well studied, to date, there are only two planners capable of handling both non-determinism and axioms. Due to this lack of support, there are no standard problems or benchmarks. Other strong FOND planners such as FOND-SAT \cite{FONDSAT}, and CFOND \cite{cfond-asp} do not have the capabilities to handle axioms. Many domains may be expressed using these features in more natural ways, and so it is imperative that we have proper support.

We address this problem by introducing \sys, an extension of the state-of-the-art FOND planner, PR2. PR2 uses logical regression to produce partial states with fewer defined assignments than a complete state would, allowing more states to be eligible to execute the plan and improving the robustness of the plan. We integrate the work by \cite{aaar} to allow for the handling of axioms, adapting it to work with conditional effects and non-determinism.

% We adapt this process to handle axioms by extending the regression approximation to account for derived variables.

Our planner outperforms the other major planners, which support this formalism: Paladinus \cite{Fraga_Pereira_Pereira_Messa_De_Giacomo_2022} and MyND \cite{Mattmüller_Ortlieb_Helmert_Bercher_2010}, across most tested domains in terms of speed, resources used, and coverage.

As a second main contribution, we introduce a suite of benchmarks and motivate the combined formalism. These new domains marry non-determinism and axioms in unique ways, playing to the strengths of the different planners. Lastly, we introduce versions of some of these benchmarks that omit axioms to highlight the importance of handling this feature. These domains lead to worse coverage with the same planner (\sys), and have worse performance in terms of policy size and completion time than the versions that support axioms.

\section{Preliminaries}

\begin{definition}[Logical Entailment]

      Given two logical formulae $A$ and $B$, logical entailment (denoted by $\models$) states that if $A \models B$ then for any model interpretation of $A$ and $B$ there is no case in which $B$ is false and $A$ is true. In other words, if $A$ is satisfied, then $B$ is also satisfied.
    \end{definition}
    A state $s$ is a function that maps all of the variables in $V$ to a defined value. A partial state $p$ denotes a partial function over these variables -- one in which zero or more variables are unassigned. States and partial states can also be referred to as assignments and partial assignments. $\bot$ denotes that the value in the function is undefined. $S$ is the set of all states, and $S_{b}$ is the set of all partial states which have assignments for only basic variables. The notation $v \in s$ is used to denote $v \in \{v' \in V | s(v') \neq \bot\}$.
    
      Any partial state can be treated as a logical formula representing a conjunction of the variable assignments. Given two partial states $p1$ and $p2$, if $p1$ entails $p2$ then any variable with an assignment in $p2$ must have the same assignment in $p1$. Formally: $\ps{1} \: \models \ps{2}$ iff $\forall v \in V, (\ps{2}(v) \neq \bot) \rightarrow (\ps{1}(v) = \ps{2}(v))$.
    
\subsection{Fully Observable Non-Deterministic Planning with Axioms}
\label{sec:pre}

Our problem is constructed similarly to SAS\textsuperscript{+} \cite{sas}. We then extend this definition to include non-determinism in a similar fashion to other FOND planners \cite{Muise_McIlraith_Beck_2012, Mattmüller_Ortlieb_Helmert_Bercher_2010} and to include axioms \cite{speck_2019, Edelkamp_Hoffmann_2005}. Our formalization is as follows:

\begin{definition}[Fully Observable Non-Deterministic Planning Problem with Axioms]

    A Fully Observable Non-Deterministic Planning Problem with Axioms (\fondx) is a 5-tuple $\Pi = \langle V, A, O, \initial, \goal \rangle$ where: 

\begin{itemize}
    \item The set of variables $\variableSet$ is the finite set of variables that compose the problem. It can be partitioned into two sets $\variablesdef$ where $V_{b}$ is the set of basic variables and $V_{d}$ is the set of derived variables. Each basic variable $v \in V$ has the domain $D_{v}$. Each derived variable $v \in V_{d}$ has the domain $\{0, 1\}$.
 
    \item $\initial$ is the initial complete state for a given problem. $\goal$ is the goal condition for a given problem, and is a partial state.

    \item $A$ is the set of axioms. An axiom takes the form $a = \langle cond_{a}, dv_{a} \rangle$ where $cond_{a}$ is a partial assignment of variables, both basic and derived, which denote the condition an axiom requires, and $dv_{a}$ denotes the derived variable that the axiom acts upon. Typically, $cond_{a}$ is called the body of an axiom and $dv_{a}$ is called the head. Axiom $a$ \textit{fires} in a given state $s$ when $s \models cond_{a}$, which leads to $s(dv_{a}) = 1$. Axioms can never be used to derive that a variable is false, but rather it is assumed false if never derived under the closed world philosophy \cite{Thiébaux_Hoffmann_Nebel_2005}.
    
    Axioms are stratified into discrete layers $A_{0} < A_{1} < ... < A_{n}$ based on the variables in $cond_{a}$. Each stratum is defined for each axiom $a$ contained therein. For every derived variable $v \in V_{d} \cup cond_{a}$, all axioms such that $v = dv_{a}$ are in the same or a lower stratum. If $v$ is negated, then each axiom such that $v = dv_{a}$ is in a strictly lower stratum. We use $A(s)$ to indicate the application of all axioms to a fixed point.

    \item $O$ is the operator set. We will consider operators that support conditional effects. Each operator $o \in O$ takes the form $\langle pre_{o}, \textit{eff}_{o} \rangle$, where $pre_{o}$ is a partial state representing the preconditions that must be satisfied for an operator to be applicable given a state, and $\textit{eff}_{o}$ is a set of outcomes, one of which will non-deterministically occur upon applying said operator. Each outcome $out \in \mathit{eff}_{o}$ is a set of tuples, each tuple contains a condition and an assignment $\{\langle cond^{1}_{o}, ps^{1}_{o}\rangle, \langle cond^{2}_{o}, ps^{2}_{o}\rangle, ..., \langle cond^{n}_{o}, ps^{n}_{o}\rangle\}$. $cond^{x}_{o}$ is a partial assignment that represents the condition needed for this effect to be applied, and $ps^{x}_{o}$ is a partial assignment that would occur if the condition is satisfied. We use progression $\prog$ to denote how an outcome of an operator is applied to a partial state, and A($\prog$) to get the derived variable values.
    \end{itemize}
    % \begin{definition}[Progression]
    %     $\prog$ is the progression of a state $s$ given an operator $o$, and an outcome $out$:
    % \[ \prog(v) = \begin{cases} 
    %       s(v) & \text{if} \: out(v) = \bot\\
    %       out(v) & \text{otherwise} \\
    %    \end{cases}
    %    \forall v \in V_{b} \: 
    % \]
    % \end{definition}

    % Derived variables are then defined by the calculation of axioms through $A(\prog)$

    % \cl{we talked about how to represent this, changing it from partial states to (b, v) would introduce new notation. I tried cleaning it up a bit, do you still lean towards the latter?}

    % \cm{I think we'll still see some pushback, but we'll see.}

     \begin{definition}[Progression with Conditional Effects]
    Let $\prog$ be the progression of a state $s$ and an outcome $out$:
    \[ \prog(v) = \begin{cases} 
          ps^{n}(v) & \text{if} \: s \models cond^{n} \\
            \:\forall \: \langle cond^{n}, ps^{n} \rangle \in out\\
          s(v) & \text{otherwise}\\
       \end{cases}
    \]
   $\qquad\qquad\qquad\qquad\qquad\forall v \in V_{b} \: $
    \end{definition}

    The solution to a FOND planning problem is a policy. While a plan is a sequential series of actions which, when applied to an initial state, produces a state which entails $\goal$, a policy is a strategy that, when followed from the initial state, produces a state which entails $\goal$. There are three primary types of policies which can be created. The first is a \textit{weak} policy, a strategy with a path to the goal but not guaranteed to achieve it. This occurs when a non-deterministic action has an outcome that leads to a path that achieves the goal, but also has an outcome that does not. The next type of policy is a strong solution. This is a policy in which all outcomes will eventually lead to a state that achieves the goal in a bounded number of steps. There are \textit{strong cyclic} solutions which allow cycles to exist. Many FOND planners, including PR2, focus on achieving strong cyclic solutions \cite{muise2024prp}. Lastly, fairness is often a consideration that has to be a made. A fair policy is one in which all outcomes of an action are possible, while an unfair policy is one in which one outcome may not be possible.
        
\end{definition}
\subsection{Logical Regression}

Our proposed planner uses logical regression to produce generalized partial states. Logical regression is the weakest precondition of an action (represented as a formula over state variables) that ensures the action achieves a given formula. We define this formula over just the basic variables of our state, with the derived variables being implicitly defined. 

\begin{definition}[Logical Regression]
 Given an operator and an outcome from the operator, letting $\phi$ be an arbitrary formula over $V_{b}$, the logical regression $\regr$ is defined by the following formula:
\[ 
\forall s \in S, \prog \models \phi \: \text{iff} \: s \models \regr.
\]
\end{definition}

Often it is useful to approximate logical regression due to the computational time it takes to compute, or requiring the regression to be of a specific form. \cite{aaar, Rintanen, Alcazar_Borrajo_Fernandez_Fuentetaja}. PR2 does not use full regression \cite{Muise_McIlraith_Belle_2014} but rather approximates it in the form of partial states, and if a state $s \in S$ entails this partial state, then it is sufficient to satisfy the post condition, i.e. it is able to execute the policy.

\begin{definition}[Approximate Logical Regression]
\[\forall s \in S, \: \prog \models \phi \text{ if } \: s \models \regrapp  \]
\end{definition}

% \citet{aaar} extends this process to account for axioms. They offer four different ways to calculate approximated regression: Naive, Relevant Variables, Post-Processing, and Contextless. Each method changes the formula from relying on all variables to only relying on basic variables. Which basic variables will be used is given through a partial state called $Support$, and each aforementioned method uses different techniques to instantiate this partial state. We focus on the second of these options: Relevant Variables. We choose this one based on the restrictions offered by the better-performing ones. Restricting the use of negative derived variables in preconditions was something we wished to avoid. Their approximated regression takes the following form \cite{aaar}:

% % \cl{fix spacing}
% \begin{align*}   \mathit{AAAR}(p_{1}, \operator, s_{1}) = \\\begin{cases} 
%       s_{1}(v) & \text{if} 
%       \:\pre{\operator}(v) \neq \bot$ and $v \in \basicVariableSet\\
%       \untparam{s_{1}}{\operator}(v) & \text{else if} 
%       \: \untparam{s_{1}}{\operator}(v) \neq \bot\\
%       \bot  &  \text{else if} \: \eff{o}(v) \neq \bot\\ 
%       \bot  &  \text{else if} \: v \in \derivedVariableSet\\ 
%       p_{1}(v) & \text{otherwise}\\ 
%    \end{cases}
% \end{align*}

% $\mathit{AAAR}(p_{1}, \operator, s_{1})$ is the the partial state that the approximated regression takes the form of. $s_{1}$ is a complete state called the context. $o$ is the operator we are regressing over. $\mathit{eff}_{o}$ is the effect of $o$. $p_{1}$ is a partial state from which the action is regressed.

\section{\sys}
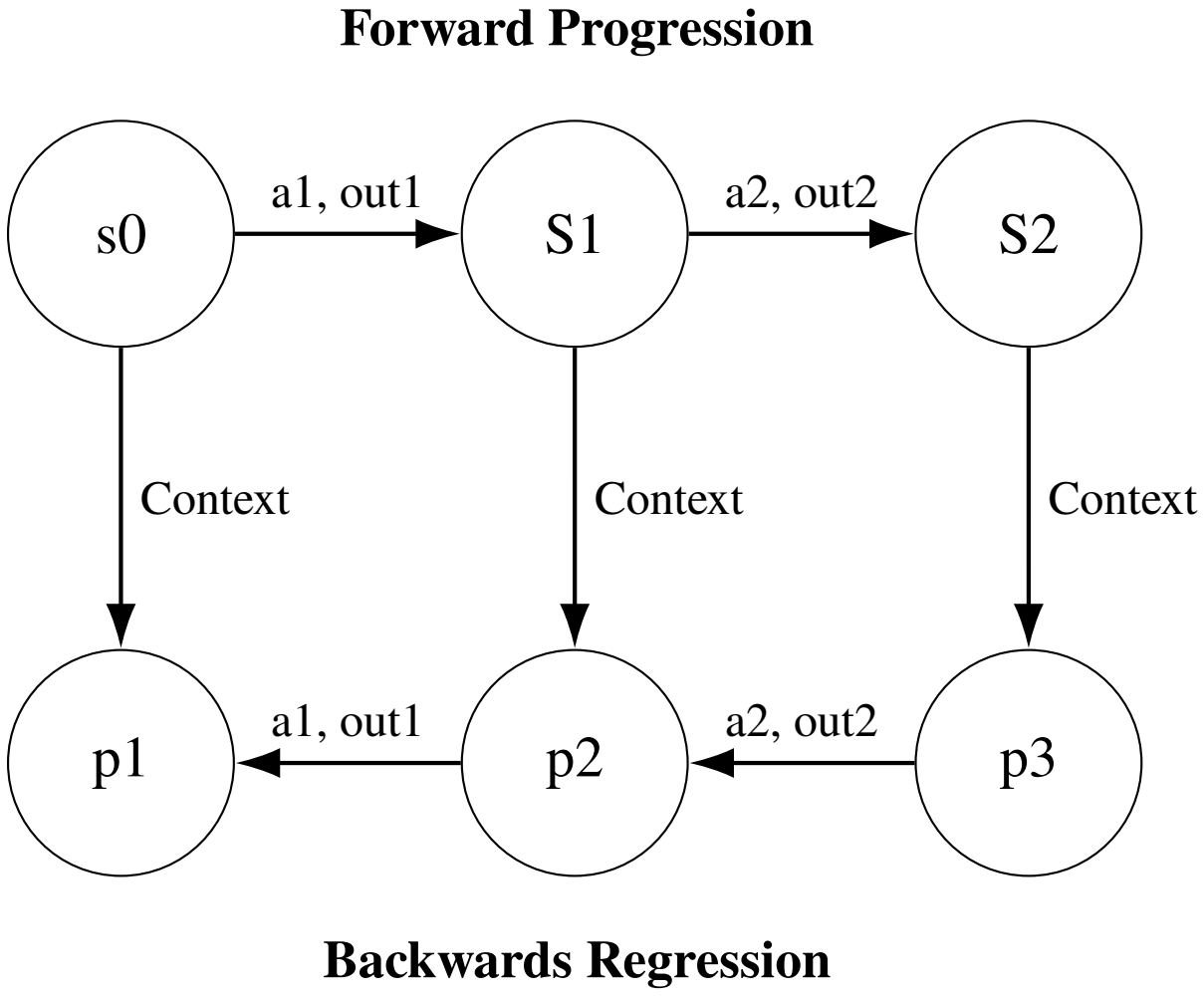
\begin{figure}[!ht]
% \centering\includegraphics[width=0.75\textwidth,height=5.5cm]{Approximated Regression.png}

\begin{tikzpicture}[scale=0.1,
    % Define standard styles for the diagram
    state/.style={
        circle, 
        draw=black, 
        minimum size=1.5cm, 
        inner sep=0pt, 
        align=center, 
        font=\large
    },
    arrow/.style={
        ->, 
        >={Latex[length=3mm, width=2mm]}, 
        thick
    },
    context label/.style={
        midway, 
        right, 
        font=\small
    },
    action label/.style={
        midway, 
        above, 
        font=\small
    }
]

    % --- Top Row (Forward Progression) ---
    \node[state] (s0) {s0};
    \node[state] (s1) [right=1.5cm of s0] {S1};
    \node[state] (s2) [right=1.5cm of s1] {S2};
    % \node[state] (s3) [right=1.5cm of s2] {S3};
    % \node[state] (s4) [right=1.5cm of s3] {S4};
    % % The goal state is further away to accommodate the long arrow
    % \node[state] (s_star) [right=2cm of s4] {s*};

    % Top Row Edges
    \draw[arrow] (s0) -- node[action label] {a1, out1} (s1);
    \draw[arrow] (s1) -- node[action label] {a2, out2} (s2);
    % \draw[arrow] (s2) -- node[action label] {a3} (s3);
    % \draw[arrow] (s3) -- node[action label] {a4} (s4);
    
    % Thick "entails" arrow
    % \draw[->, >={Latex[length=4mm, width=3mm]}, line width=3pt] 
        % (s4) -- node[action label] {entails} (s_star);

    % --- Bottom Row (Backwards Regression) ---
    % Positioned relative to the top nodes to ensure vertical alignment
    \node[state] (p1) [below=2cm of s0] {p1};
    \node[state] (p2) [below=2cm of s1] {p2};
    \node[state] (p3) [below=2cm of s2] {p3};
    % \node[state] (p1) [below=2cm of s3] {p1};
    % \node[state] (p0) [below=2cm of s4] {p0};
    % \node[state] (s_star_bot) [below=2cm of s_star] {s*};

    % Bottom Row Edges (Note: Direction is Right to Left)
    \draw[arrow] (p2) -- node[action label] {a1, out1} (p1);
    \draw[arrow] (p3) -- node[action label] {a2, out2} (p2);
    % \draw[arrow] (p1) -- node[action label] {a3} (p3);
    % \draw[arrow] (p0) -- node[action label] {a4} (p1);
    
    % % Goal Achieving Action arrow
    % \draw[arrow] (s_star_bot) -- node[above, align=center, font=\small] {Goal\\Achieving\\Action} (p0);

    % --- Vertical Context Edges ---
    \draw[arrow] (s0) -- node[context label] {Context} (p1);
    \draw[arrow] (s1) -- node[context label] {Context} (p2);
    \draw[arrow] (s2) -- node[context label] {Context} (p3);
    % \draw[arrow] (s3) -- node[context label] {Context} (p1);
    % \draw[arrow] (s4) -- node[context label] {Context} (p0);

    % --- Titles ---
    % Calculate center point for titles
    \node[above=0.3cm of s2, font=\bfseries, xshift=-3cm] {Forward Progression};
    \node[below=0.3cm of p3, font=\bfseries, xshift=-3cm] {Backwards Regression};

\end{tikzpicture}

  \caption{Diagram of how each partial state from approximated regression is calculated.}
  \label{fig:diagram}
\end{figure}

PR2 \cite{muise2024prp} is a FOND planner that aims to produce strong cyclic policies through repeated application of weak searches (calls to classical planners). As with some other planners \cite{GRENDEL, cfond-asp, FONDSAT, Muise_McIlraith_Beck_2012}, PR2's policies are composed of partial state plans. These policies are constructed from pairs of partial states and actions, where, when a state entails a partial state, the corresponding action is applicable. 

These partial state-action pairs are produced through approximating logical regression. By producing a partial state that fulfills the necessary conditions to execute the action, follow the policy, and achieve the goal, we can reduce the amount of information that is required to complete the plan and make it more general in the process. The formula used to achieve this is called PRIMF \cite{Muise_McIlraith_Belle_2014}. This formula accounts for conditional actions. We will be using the work from \citet{aaar} to extend this to allow it to work in the presence of axioms.

% Figure \ref{fig1} shows a high-level view of how PR2 produces these partial states when creating its policy. First, a forward weak plan is produced. From an initial state, a plan is created that satisfies the goal. These forward states will be used as the context when approximating regression. 

% From the goal state, which in figure \ref{fig1} we will call $p0$, we attempt to regress through the penultimate action in our plan using the final state in our forward execution. This produces a partial state $p1$ that satisfies the following conditions: this state is capable of executing $a4$ and following the policy to produce a state which satisfies the goal condition.

Given a partial state $ps$ and a complete state called the context $s_{c}$, as well as an action $o$ and outcome $out$ such that $\prog \models ps$, we can produce $r$, a partial state which represents $\regrapp$.

% \cl{had to change primf to make it work with support being explicitly a partial state}
\begin{definition}[PRIMF]
\label{formula:1}
    $ \regrapptwo(v) = \begin{cases} 
          Support(s_{c}, \operator)(v) & \text{ if } v \in Support(s_{c}, \operator)\\
          \bot & \text{ else if } v \in Added(s_{c}, \operator, out)\\ &\:\:\:\land\: v \notin Support(s_{c}, \operator)\\
          ps(v) & otherwise\\
       \end{cases}
    $
    $\text{ }\text{ }\text{ }\forall v \in V_{b} \: $
    \end{definition}

In the above formula, $Support$ is a partial state who, when the operator is applied to it, entails the same conditions that would be entailed by the context. Added is a partial state whose values would be changed due to the application of a specific outcome of the operator on the context state.

% $Support = pre_{o} \cup \displaystyle\bigcup_{i=1...n} \bigcup_{\langle cond^{i}_{o}, ps^{i}_{o} \rangle \in \mathit{eff}^{i}_{o}} cond^{i}_{o}$

\[Support(s_{c}, \operator)(v) = \begin{cases}
    s_{c}(v) &\text{ if } pre_{o}(v) \neq \bot\\
    s_{c}(v) &\text{ else if } cond^{i}_{o}(v) \neq \bot 
    \\ &\:\:\forall \:\textit{out}^{i}_{o} \in \textit{eff}_{o}, \forall\: cond^{i}_{o} \in \textit{out}^{i}_{o}
\end{cases}\]
$\qquad\qquad\qquad\qquad\qquad\forall v \in V_{b} \: $
% \end{cases}pre_{o} \cup \displaystyle\bigcup_{i=1...n} \bigcup_{\langle cond^{i}_{o}, ps^{i}_{o} \rangle \in \mathit{eff}^{i}_{o}} cond^{i}_{o}$

\begin{align*}
    Added(s_{c}, \operator, out)(v) = ps^{i}_{o}(v) \text{ if } s_{c} \models cond^{i}_{o} \\\:\forall \langle cond^{i}_{o}, ps^{i}_{o}\rangle \in out
\end{align*}
$\qquad\qquad\qquad\qquad\qquad\qquad\quad\forall v \in V_{b} \: $

% \{v | \langle cond, ps \rangle\ \in \mathit{eff}, ps(v) \neq \bot, \text{ and } s_{c} \models cond\}$
\begin{algorithm}[!ht]
\caption{$rel\_var$}
\hspace*{\algorithmicindent}\textbf{Input:} partial state $pre_{o}$, set of conditional variables $con$, state $s_{c}$\\
\hspace*{\algorithmicindent}\textbf{Output:} partial state $rel\_var$\\
\begin{algorithmic}[1]

\State $rel\_var = \text{empty state}$
\State $q = \text{empty queue}$
\State $Seen = \emptyset$
\For{$v$ in $pre_{o} \cup con$ such that $v \in \derivedVariableSet$}
    \State $q.push(v), Seen = Seen \cup \{v\}$
\EndFor
\While{$!q.empty()$}
    \State $v = q.pop()$
    \For{$a \in A$}
        \If{$dv_{a} == v$}
            \For{$v' \in cond_{a}$}
                \If{$v' \in \basicVariableSet$}
                    \State $rel\_var(v') = s_{c}(v')$
                \ElsIf{$v' \notin Seen$}
                \State $q.push(v'), Seen = Seen \cup \{v'\}$
                \EndIf
            \EndFor
        \EndIf
    \EndFor
\EndWhile
\State return $rel\_var$
\end{algorithmic}
\label{alg:1}
\end{algorithm}

\citet{aaar} extends PRIMF to account for axioms but drops conditional effects. They offer three different ways to calculate approximated regression: Naive, Relevant Variables, Post-Processing. Each method changes the formula from relying on all variables to only relying on basic variables, and is defined by the instantiation of $Support$. We focus on the second of these options: Relevant Variables. We choose this one as it is more expressive than naive, and Post-Processing further restricts the problem to not include negative derived variables. While this can be avoided through compilation \cite{grundke2026pddl}, we opted to avoid this as we want this operation to be as fast as possible, since it occurs many times per search. 

% % \cl{fix spacing}
% \begin{align*}   \mathit{AAAR}(p_{1}, \operator, s_{1}) = \\\begin{cases} 
%       s_{1}(v) & \text{if} 
%       \:\pre{\operator}(v) \neq \bot$ and $v \in \basicVariableSet\\
%       \untparam{s_{1}}{\operator}(v) & \text{else if} 
%       \: \untparam{s_{1}}{\operator}(v) \neq \bot\\
%       \bot  &  \text{else if} \: \eff{o}(v) \neq \bot\\ 
%       \bot  &  \text{else if} \: v \in \derivedVariableSet\\ 
%       p_{1}(v) & \text{otherwise}\\ 
%    \end{cases}
% \end{align*}

% $\mathit{AAAR}(p_{1}, \operator, s_{1})$ is the the partial state that the approximated regression takes the form of. $s_{1}$ is a complete state called the context. $o$ is the operator we are regressing over. $\mathit{eff}_{o}$ is the effect of $o$. $p_{1}$ is a partial state from which the action is regressed.

To combine these formula, we will be doing two things. The first is to undefine all derived variables. Derived variables may be implicitly represented by only basic variables \cite{aaar}. 

The second step will be to modify $Support$. We still want $Support$ to be able to handle conditional effects and the preconditions of an operator, but also to ensure that any required derived variables are still given the same assignment. 

\subsection{Modifying Approximate Regression}

To modify our version of approximate regression, we will adopt the Relevant Variables method from \citet{aaar}, adapted to handle conditional effects. This is done by ensuring that the derived variables included in conditions, whether or not the condition was satisfied, evaluate to the same value. The relevant variables will be calculated using Algorithm \ref{alg:1} and can be further optimized by storing just the variables for each precondition and only building the partial state once the context state is known.

We now introduce our approximate regression. Given a partial state $ps$ and a second state called the context $s_{c}$, as well as an action $o$ and outcome $out \in o$ such that $\prog \models ps$, we can produce $r$, a partial state which constitutes an approximated regression. Figure \ref{fig:diagram} shows where these values come from in practice. The context state is given through the application of a policy. The partial states are given through repeated regression, with the last partial state being the goal state. Actions and outcomes are given through a policy. Assume $p3$ is the goal. If you take state $s1$ and apply $a2$ to achieve $s2 \models p3$, then we can calculate $p2 = r(s_{c}, o, out, ps)$. The actual regression formula is the same as formula \ref{formula:1}, with derived variables undefined by only considering basic variables, and with a new $Support$ instantiated as follows:

% \begin{align*}
% Support = \hspace{1mm} &pre_{o} \cup relevant\_var(pre_{o}, s) \hspace{1mm} \cup \\
% &\displaystyle\bigcup_{\substack{i=1...n \\ \langle cond^{i}_{o}, ps^{i}_{o} \rangle \in \mathit{eff}^{i}_{o}}}relevant\_var(cond^{i}_{o}, s)
% \end{align*}

\[con(o) = cond^{i}_{o}(v) \neq \bot 
    \\ \:\forall \textit{out}^{i}_{o} \in \textit{eff}_{o}, \forall cond^{i}_{o} \in \textit{out}^{i}_{o}\]
\[Support(s_{c}, \operator)(v) = \begin{cases}
    s_{c}(v) \text{ if } pre_{o}(v) \neq \bot\\
    s_{c}(v) \text{ else if } cond^{i}_{o}(v) \neq \bot 
    \\ \:\:\:\:\forall \textit{out}^{i}_{o} \in \textit{eff}_{o}, \forall cond^{i}_{o} \in \textit{out}^{i}_{o}\\
    s_{c}(v) \text{ else if } 
    \\ \:\:\:\:rel\_var(pre_{o}, con(o), s_{c})(v) \neq \bot
\end{cases}\]
$\qquad\qquad\qquad\qquad\:\:\:\forall v \in V_{b} \: $

As for adapting these methods to handle non-determinism, little work is needed. PR2 performs regression assuming a specific determinized path has been chosen, I.e., the specific $out \in \mathit{eff}_{o}$ is already known. Therefore, any considerations with FOND have been implicitly addressed. With all considerations handled, we call the planner which employs this formula \sys. A soundess proof sketch for this approximate regression algorithm is found in the extended version.

% The next question is whether this partial-state approximation can be further improved. \citet{aaar} does offer more general representations of $Support$. The reason is the restriction imposed by that method: negative derived variables cannot be included in conditions or preconditions. The translator that is in PR2 uses an all-outcomes determination translation and optimizes the output SAS file. These transformations may introduce negative derived variables into the preconditions and conditions of axioms, making use of post-processing, even with intelligent domain design, infeasible. Additionally, full regression is far too expensive a computation, assuming we wish for it to be in the form of a partial state \cite{aaar, Rintanen}, considering that PR2 computes this formula for every state it encounters. To be able to handle more complex approximated regressions, further compilation and pruning of the problem would have to take place.

% Another consideration is the inclusion of derived variables in goal states. Due to our approximation-based regression, the goal state is used as the initial state $ps$ in the approximated regression. We, therefore, have to reduce the derived variables to only basic variables. We use the final state of the forward progression as the context and regress over a special action called the goal-achieving action. This action has the goal conditions as preconditions, and the effect is to solve the instance. This allows us to remove derived variables from the goal. 

\section{FOND-Axiom Benchmark}

Due to a lack of formalism support across the literature, including both non-determinism and axioms, benchmarks for such formalisms are scarce. To address this lack of support, as a main contribution we introduce seven new domains which incorporate these language features in unique ways.

Many of the domains we present are combinatorial games. These are sequential games with perfect information, typically played by two players. These kinds of games are a seamless fit given our formalism, as the act of playing with an opponent is naturally non-deterministic. They also often have many characteristics that are most naturally represented by axioms, such as transitive properties like reachability.

For each of the following domains except for two we also offer a non-axiom version that attempts to faithfully recreate the same domain as the axiom version. For a game like Nim this means not using counters to pick the stones as the axiom version allows any three stones to be selected. All domains and problem are published on GitHub \cite{fondaxiom} and further description will be given in the appendix.

\subsubsection{Chomp}

Chomp is a combinatorial game introduced by \citeauthor{chomp} \cite{chomp}. The game consists of a rectangular grid of squares, often depicted as a chocolate bar. Players alternate selecting a piece of chocolate to remove it from the grid. This choice also removes all pieces to the east or south of the selected chocolate piece. The goal of the game is to have the opponent select the last piece of chocolate.

% We introduce non-determinism into the problem to represent the actions an opponent might take. The planner must produce a strategy for any given strategy an opponent might produce. Axioms are used to determine which pieces of chocolate are still available to be chosen. Every time a piece is selected, axioms recursively remove all pieces to its right and below it, then repeat the process.

% The non-axiom version of this uses an action called propogate which mimics the recursive nature of axioms. Instead of using axioms to determine which pieces are available, after selecting a piece it is given a sentinel value called ''check'' and this sentinel value is iteratively passed to pieces which would need to be checked and removed.

\subsubsection{Regenerative Chomp}
% \subsection{Chomp Again}

Regenerative Chomp is a variation on Chomp in which pieces are not removed after being chosen. This allows the repeated selection of the same piece. While uninteresting as a game, this is an interesting problem as it becomes a matter of planning until the non-deterministic action selection ends the game. If the goal is to have the opponent eat the last piece of chocolate, the optimal strategy is to have the opponent repick until they non-deterministically choose the top-left corner. This game relies on fairness, as it only terminates when a specific outcome is chosen.

\subsubsection{Angel and Devil}

The angel and devil domain is based on the combinatorial game called the angel problem, first introduced by \citeauthor{conway1996angel} \cite{conway1996angel}. In the canonical game, an angel (player one) is placed on an infinite grid and can move k squares in the cardinal directions on its turn. After each angel movement, the devil (player 2) can block off any square on the grid. The objective of the game is to determine whether the devil has a winning strategy to trap the angel so that it has no legal moves, or whether the angel has a strategy avoid being captured indefinitely. In our version of the problem we use a small finite grid. We introduce two versions of the problem: one from the angel's perspective and one from the devil's perspective. The goal in the angel perspective is to move to the edge of the grid. The devil attempts to stop the angel non-deterministically. In the devil perspective the angel can move any number of squares. This version of the game will always end in a devil's victory, because on a finite grid, an angel has only a finite number of moves.

% Non-determinism is used to decide the move of the angel or devil whose perspective is not stated. This ensures that a policy exists for any opponent's strategy. From the angel's perspective, axioms are used naively, simply replacing values that would otherwise be given by action effects. The devil's perspective uses recursive axioms to determine if a path exists from the angel to its goal. In the angel perspective the axioms only act as substitution for basic variables and so the translation is trivial. For the devil's perspective we allow the angel to take repeated moves, non-deterministically changing turns after each movement.

\subsubsection{Unstable Blocksworld}

Unstable Blocksworld is a twist on the classic blocksworld domain \cite{gupta1992complexity}, with the axioms extended so that the user is clumsy. In this version, every time the user attempts to stack a block on a tower, they either succeed or knock both the block they were holding and the block on the top of said tower onto the table. 

This domain is the only domain in which backtracking is viable. This domain is not included in the suite of non-axiom versions. Modelling variables such as ``above'' without using recursive definitions is quite cumbersome, and blocksworld is already well-studied.

% In every other domain, you cannot return to the same state you were in before, but in this domain, you can: this domain tests how well cycles can be discovered.

% This domain is not included in the suite of non-axiom versions. Modelling variables such as ``above'' without using recursive definitions is quite cumbersome, and blocksworld is already well-studied.

\subsubsection{Nim}

Nim is a classic combinatorial game \cite{bouton1901nim, moore1910generalization}, often played with marbles. In this game, $N$ marbles are split into $M$ piles, and two players alternate picking between one and three marbles from one of the piles. The winner is the player who picks up the last marble from the last pile. We used axioms to encode modularity into the problem, allowing a player to select three marbles when three are available, regardless of their relative positions.

% Our axiom-free version forgoes modularity and gives the marbles an order, having the players select one to three from the beginning of that order.

\subsubsection{Hackenbush}

Hackenbush is the last combinatorial problem that we introduce. This game is a pen-and-paper game, as defined by \cite{Hearn_2021}. It consists of connected lines colored either red or blue. These lines must be connected to the table, or the bottom of the page, either directly or transitively. Each player is assigned a colour. Alternating turns, the players select or ''chop'' a line of their colour. This removes the line from the game and all lines that relied on it to connect to the table. The game ends when the last line is cut, and the player who made the last move wins. 

% Again, non-determinism is used to ensure that all strategies are accounted for, and axioms are used to recursively determine which lines are connected to the table and therefore eligible for selection.

% To our knowledge, there is no definitive reference for hackenbush problems. To ensure our construction of problems is unbiased, we use a selection of problems from Caribou Contests \cite{caribou}, which offer a wide selection of problems of increasing difficulty, and was the only collection of existing games we were able to find.  

% To model hackenbush without axioms we again use a version of propogation. After a cut is made we recalculate what is connected to a table one iteration at a time. Starting with the base (anything connected directly) we then make anything attached to this ''connected\_to\_table''.

% \begin{figure}[!ht]
%     \centering
%     \includegraphics[width=0.5\linewidth]{image.png}
%     \caption{An example game of hackenbush, courtesy of https://cariboutests.com/games/hackenbush.php \cite{caribou}}
%     \label{fig:hackenbush}
% \end{figure}

\subsubsection{PPLTL}

The last domain is a pre-existing one due to \cite{Giacomo_Favorito_Fuggitti_2022}. This domain contains three different problems: Blocksworld, Robot, and Rover, augmented to include pure past linear temporal logic compiled into the domain theory by way of derived predicates. While the full domain had 290 instances, we selected 60 instances, evenly distributed across the domains, to be representative of the problem set. This was done by selecting instances 2, 7, 12 for each robot version, 1, 6, 11, 16 for blocksworld, and 1, 6, 11, 16, 21, 26, 31, 36 for each rover.

\section{Results}

We ran our experiments on a computer running Ubuntu 24.04 with an Intel(R) Xeon(R) Gold 5218 CPU @ 2.30GHz and 128 GB of RAM, although we capped the amount of memory each problem instance may use to 4GB. Each planner, aside from resource limits, was run with default settings.

We show that our planner \sys outperforms the alternative planners: Paladinus and MyND across our eight domains. Our coverage is significantly improved over all instances, and our policy size and average time have a slight improvement as well.

\subsection{Comparison of Planners}

We aim to compare \sys with Paladinus and MyND in terms of coverage, time to completion, and policy size. Each planner was given 4GB of memory and 60 minutes to solve an instance. All planners were run on a default configuration.

Table \ref{table:1} gives general details for each planner we tested. It shows the coverage for each, the number of instances which timed out, and the number of instances which ran out of memory. Overall, \sys did outperform the competition, having better coverage in 6 of the 8 domains. The two domains where it didn't perform the best: nim and chomp, domains where MyND was the leader. Nim in particular was a domain that the planners struggled to handle with Paladinus and \sys having memory issues.

The domain which best exemplify the strength of \sys is regenerative chomp. This domains focuses on handling exponential growth as the problem size increases. Exponential growth is managed with \sys by reducing the number of states produced by approximate regression. Most of the variables present in the domain are not explicitly needed to formulate a strategy, such as \textit{selected}. In regenerative chomp, for example, the winning strategy is to ignore \textit{selected} unless it specifically selects the losing piece. This strategy, produced by \sys, reduces the policy size and the planner's resource costs by orders of magnitude.

\begin{table}[!htb]
\centering
\begin{tabular}{||c | c | c | c||} 
 \hline
 Planner & Coverage & \# Timed out & \# Mem out \\ 
 \hline\hline
 \multicolumn{4}{|c|}{\textbf{Angel And Devil (Angel)}}\\ 
 \hline
 \sys & \textbf{25/32} & 0 & 7 \\
 \hline
 Paladinus & 16/32 & 16 & 0 \\ 
 \hline
 MyND & 18/32 & 14 & 0 \\
 \hline\hline
 \multicolumn{4}{|c|}{\textbf{Angel And Devil (Devil)}}\\ 
 \hline
 \sys & \textbf{10/45} & 1 & 34 \\
 \hline
 Paladinus & 7/45 & 0 & 38 \\ 
 \hline
 MyND & 5/45 & 3 & 37 \\
 \hline\hline
 \multicolumn{4}{|c|}{\textbf{Chomp}}\\ 
 \hline
 \sys & 21/28 & 0 & 7 \\
 \hline
 Paladinus & 26/28 & 2 & 0 \\
 \hline
 MyND & \textbf{28/28} & 0 & 0 \\
 \hline\hline
\multicolumn{4}{|c|}{\textbf{Regenerative Chomp}}\\ 
 \hline
 \sys & \textbf{28/28} & 0 & 0 \\
 \hline
 Paladinus & 5/28 & 11 & 12 \\
 \hline
 MyND & 7/28 & 2 & 19 \\
 \hline\hline
 \multicolumn{4}{|c|}{\textbf{Hackenbush}}\\ 
 \hline
 \sys & \textbf{15/26} & 2 & 9 \\
 \hline
 Paladinus & 14/26 & 10 & 2 \\
 \hline
 MyND & 13/26 & 10 & 3 \\
 \hline\hline
 \multicolumn{4}{|c|}{\textbf{Nim}}\\ 
 \hline
 \sys & 22/55 & 0 & 33 \\
 \hline
 Paladinus & 25/55 & 2 & 28 \\
 \hline
 MyND & \textbf{36/55} & 17 & 2 \\
 \hline\hline
 \multicolumn{4}{|c|}{\textbf{Unstable Blocksworld}}\\ 
 \hline
 \sys & \textbf{10/10} & 0 & 0 \\
 \hline
 Paladinus & 6/10 & 0 & 4 \\
 \hline
 MyND & 8/10 & 2 & 0 \\
 \hline
 \multicolumn{4}{|c|}{\textbf{PPLTL}}\\ 
 \hline
 \sys & \textbf{44/60} & 14 & 2 \\
 \hline
 Paladinus & 17/60 & 34 & 9 \\
 \hline
 MyND & 32/60 & 28 & 0 \\
 \hline
\end{tabular} 
\caption{Planner Coverage and Resource Usage Across all Domains}
\label{table:1}
\end{table}

\begin{figure*}[!htb]
\centering
    \includegraphics[width=0.33\linewidth]{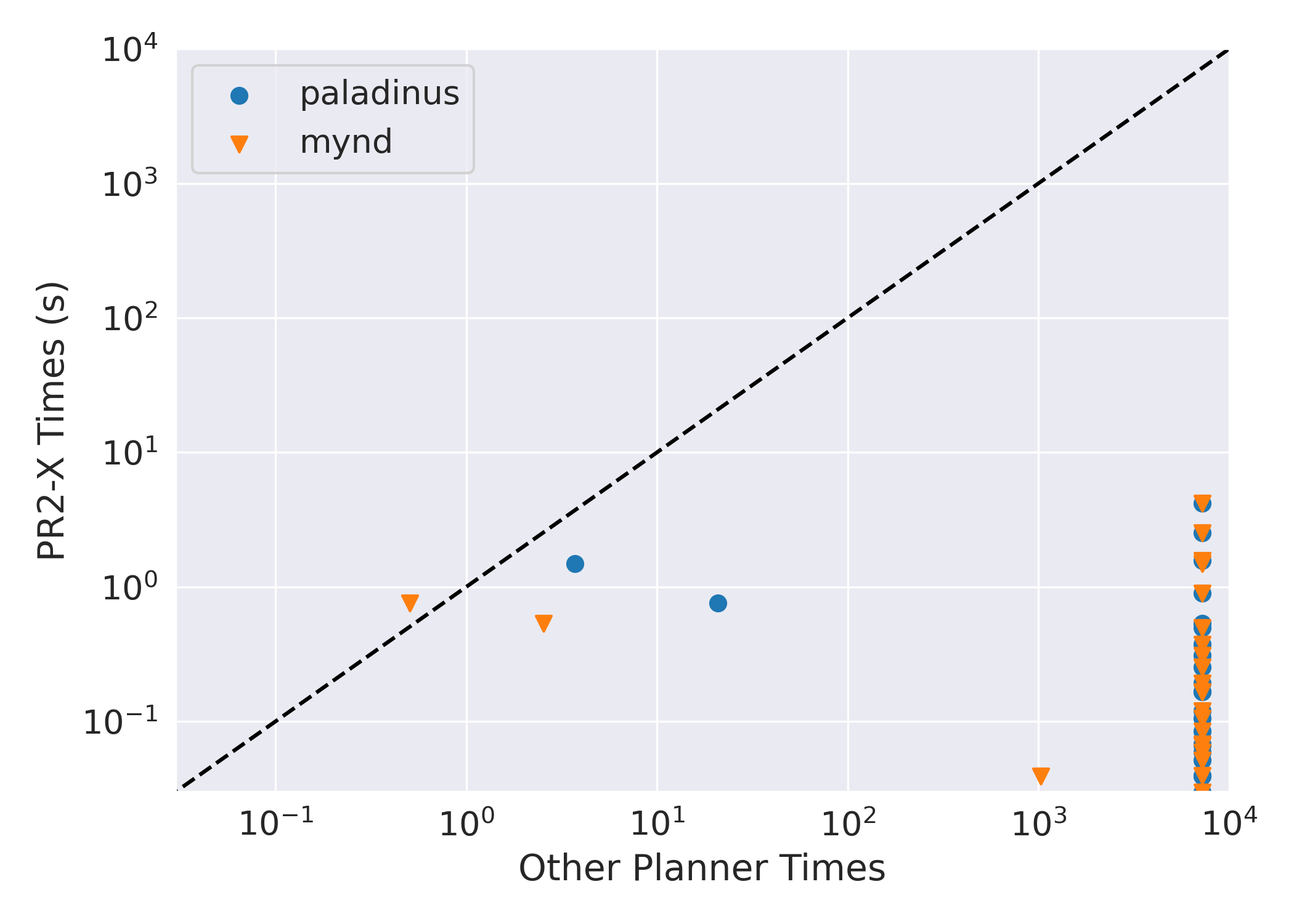}\hfil
    \includegraphics[width=0.33\linewidth]{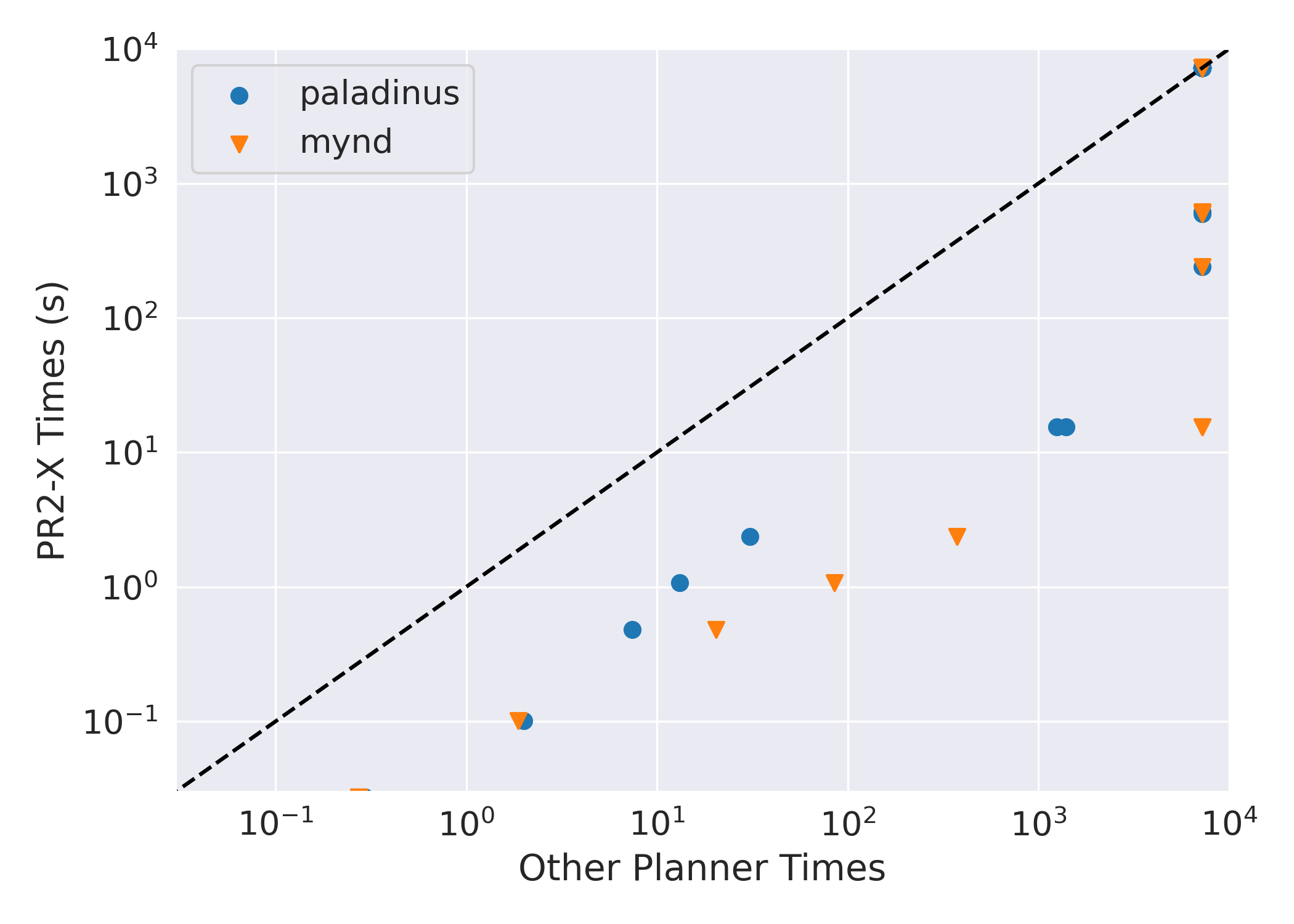}\hfil
    \includegraphics[width=0.33\linewidth]{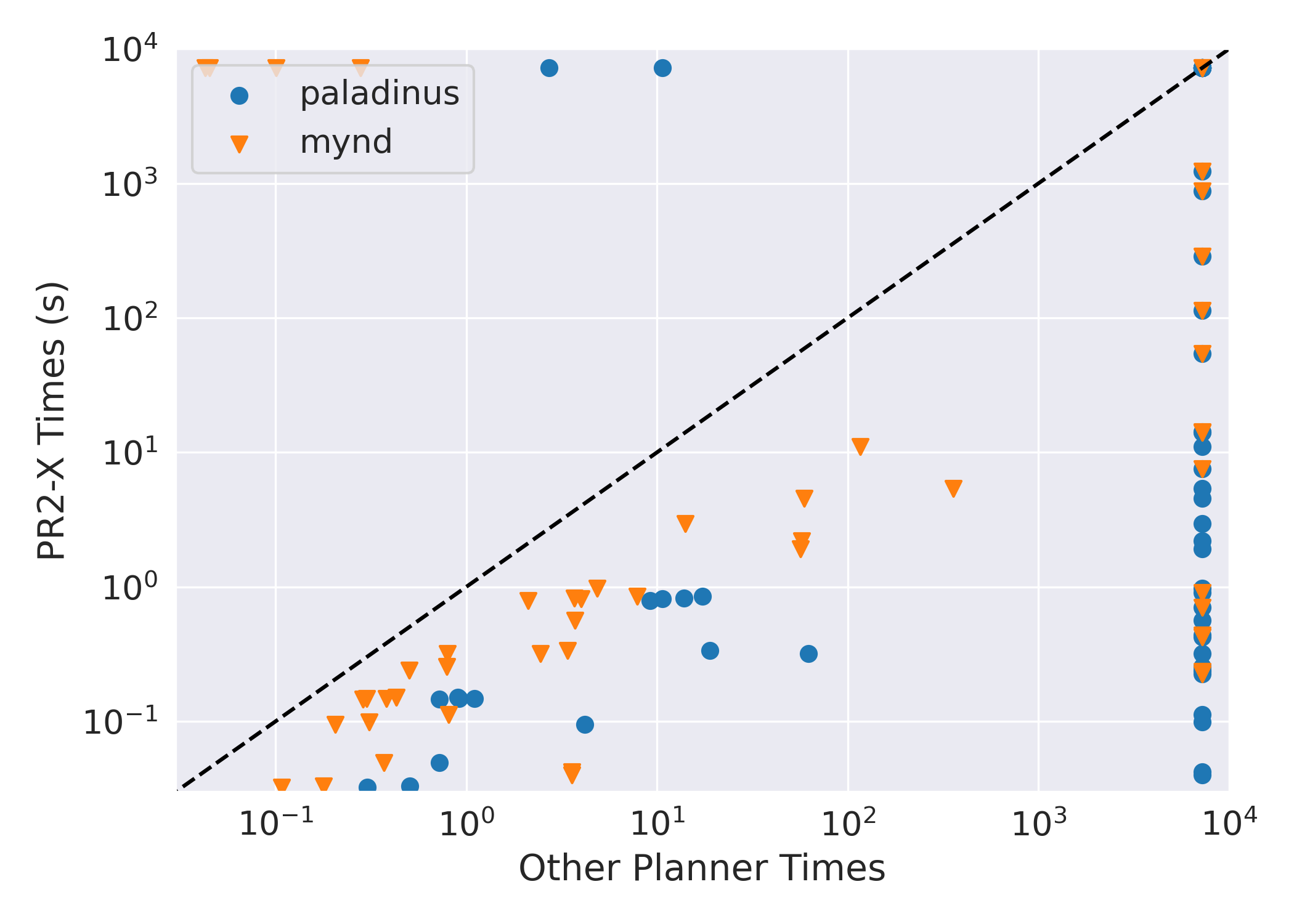}\hfil
\caption{Regenerative Chomp, Angel Devil (Devil), and PPLTL time analysis}
\label{fig:times}
\end{figure*}

\begin{figure*}[!htb]
\centering
    \includegraphics[width=0.33\linewidth]{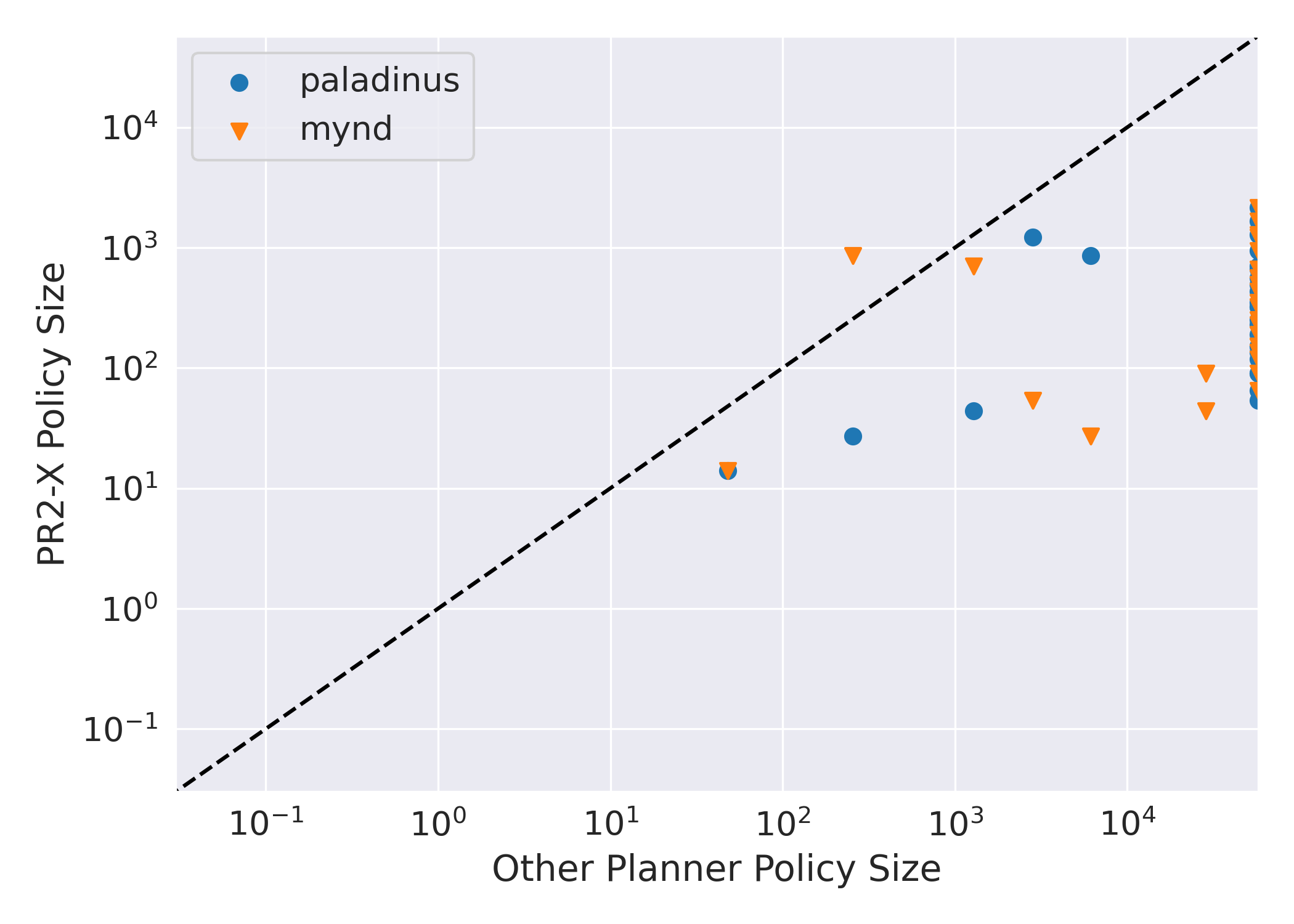}\hfil
    \includegraphics[width=0.33\linewidth]{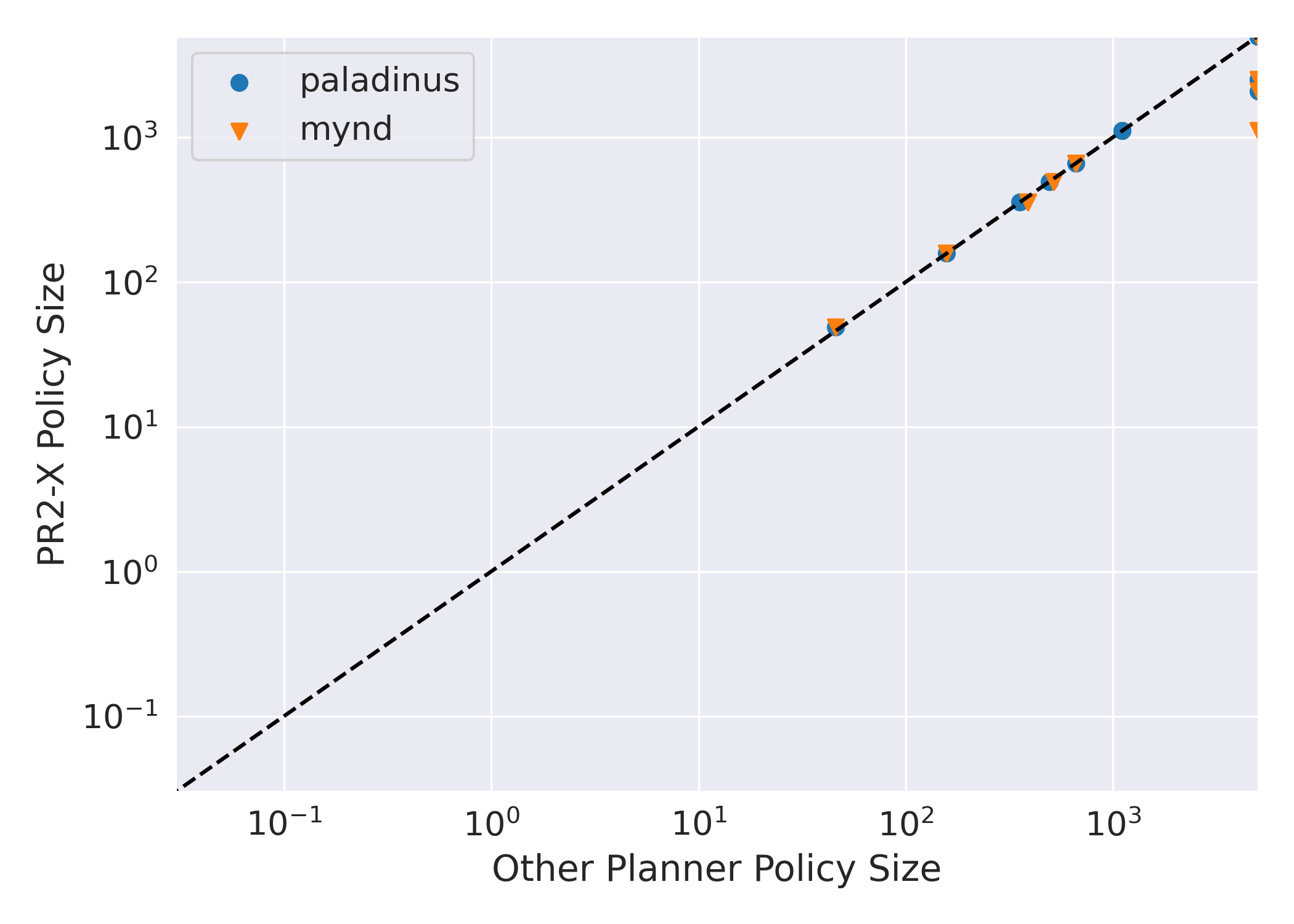}\hfil
    \includegraphics[width=0.33\linewidth]{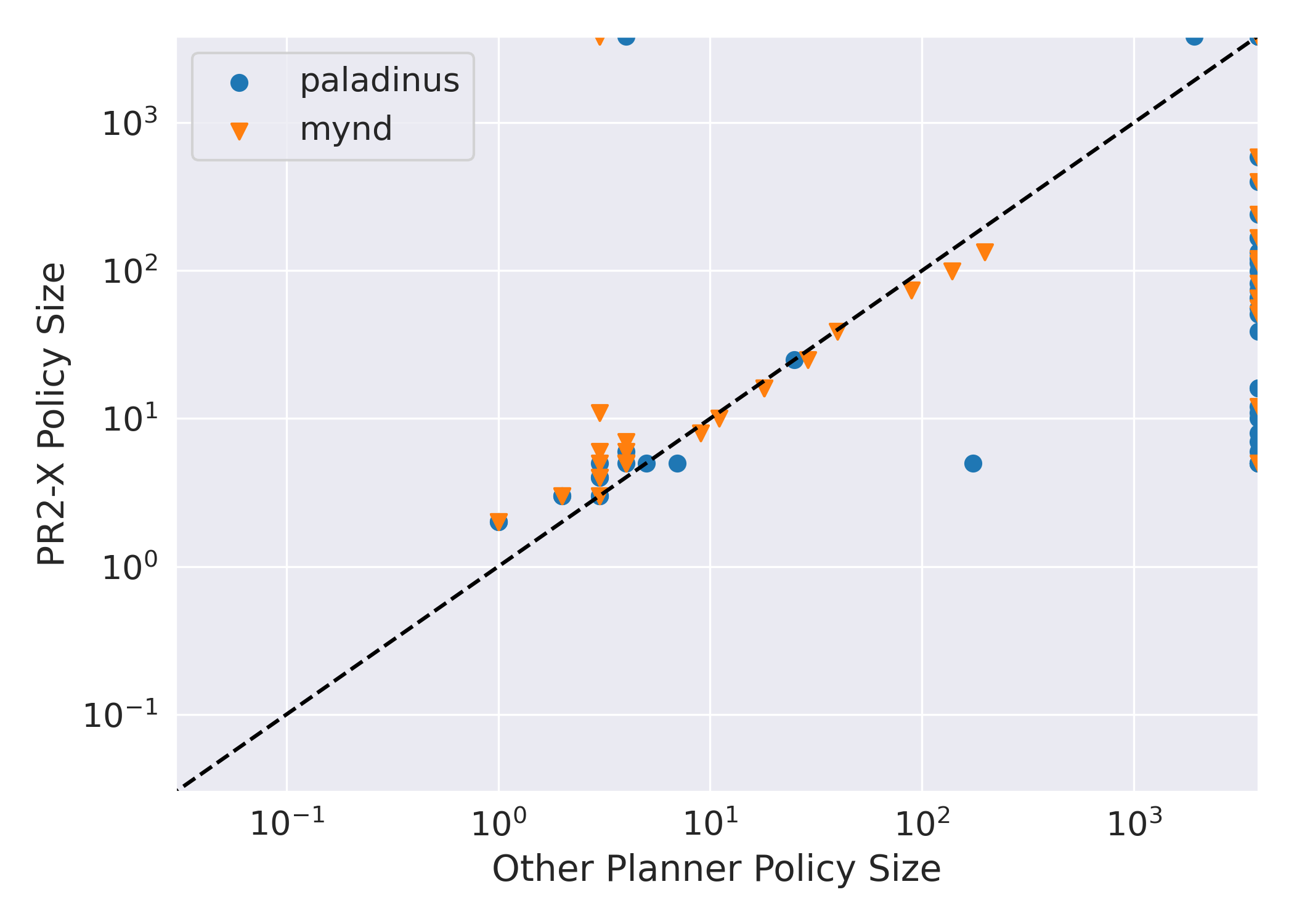}\hfil
\caption{Regenerative Chomp, Angel Devil (Devil), and PPLTL policy analysis}
\label{fig:policies}
\end{figure*}

\begin{figure*}[!htb]
  \centering
  \begin{subfigure}{0.32\textwidth}
    \includegraphics[width=1\linewidth]{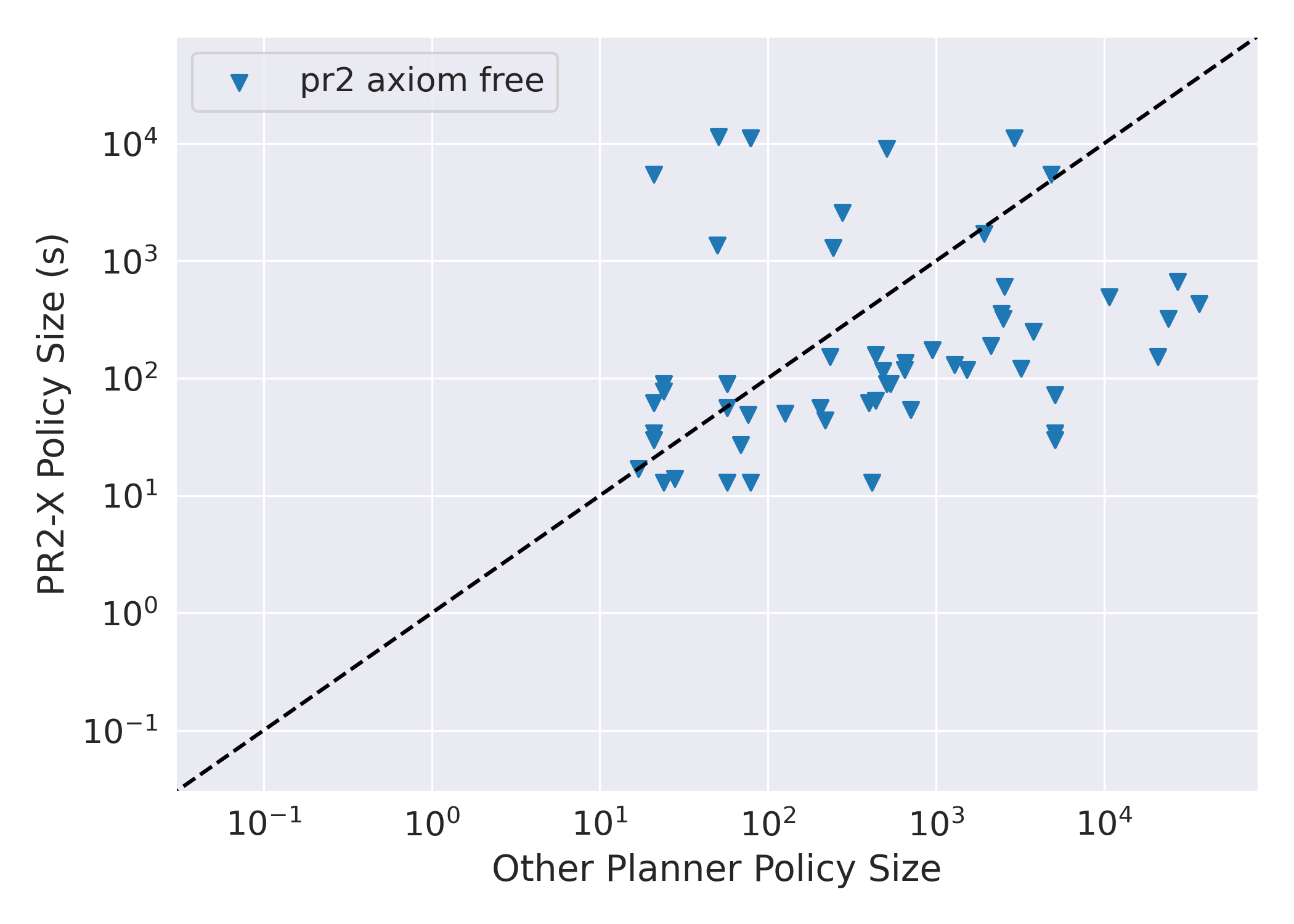}
    \caption{Axiom free domain's policy size compared to domains with axioms}
    \label{fig:fig8}
  \end{subfigure}
    \hfill
  \begin{subfigure}{0.32\textwidth}
   \includegraphics[width=1\linewidth]{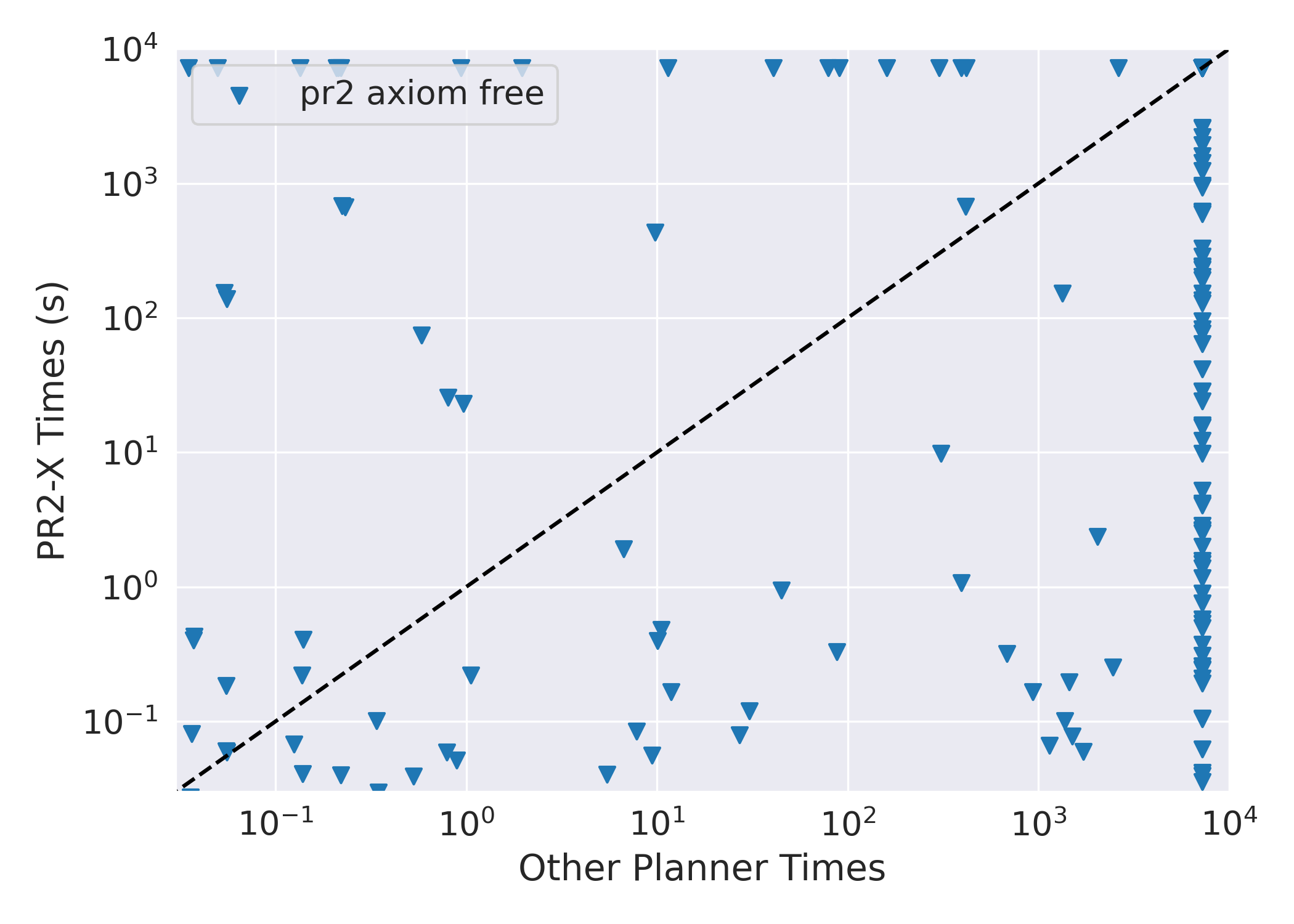}
    \caption{Axiom free domain's time comparison compared to domains with axioms}
    \label{fig:fig10}
  \end{subfigure}
  \hfill
  \begin{subfigure}{0.32\textwidth}
    \includegraphics[width=1\linewidth]{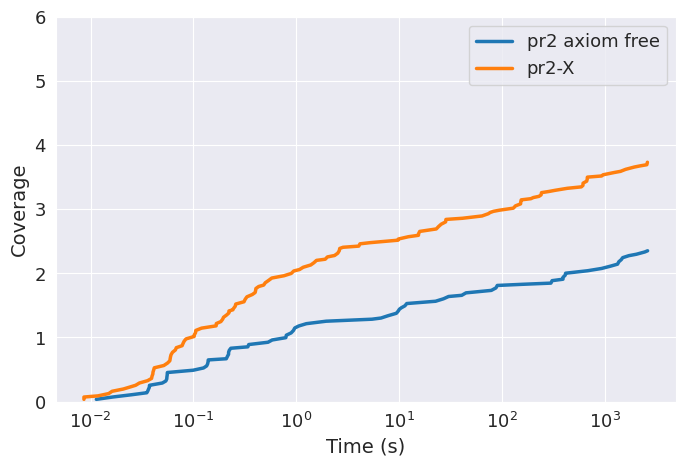}
    \caption{Coverage of \sys run on domains with axioms and PR2 run on domains without}
    \label{fig:fig9}
  \end{subfigure}
  \caption{Axiom domains compared to axiom free domains}
\end{figure*}

Figure \ref{fig:times} compares the times of \sys against the times of other planners in three exemplary domains. Figure \ref{fig:policies} compares the same three domains, but with policy size being the metric instead of time. The leftmost is regenerative chomp, the middle is angel and devil (devil), and the rightmost is the PPLTL domain. Any datapoints below the middle dashed line represent instances we have improved upon. Instances on the edge of the graph are data points where the instance was not solved. Blue data points are Paladinus times; orange is MyND. These domains show the best, three performances from \sys. The best domain for \sys was regenerative chomp. We were able to handle the exponential policy blow up significantly better than other planners. Notably, when they did manage to solve an instance, they had better policies. Both angel and devil (devil) and the PPLTL domain were also strongly in favour of \sys. While the policies tended to end up very similar across all planners, \sys was able to calculate the plans significantly faster. The results for the other domains can be found in the Appendix.

\begin{figure}[!tb]
\centering
    \includegraphics[width=1\linewidth]{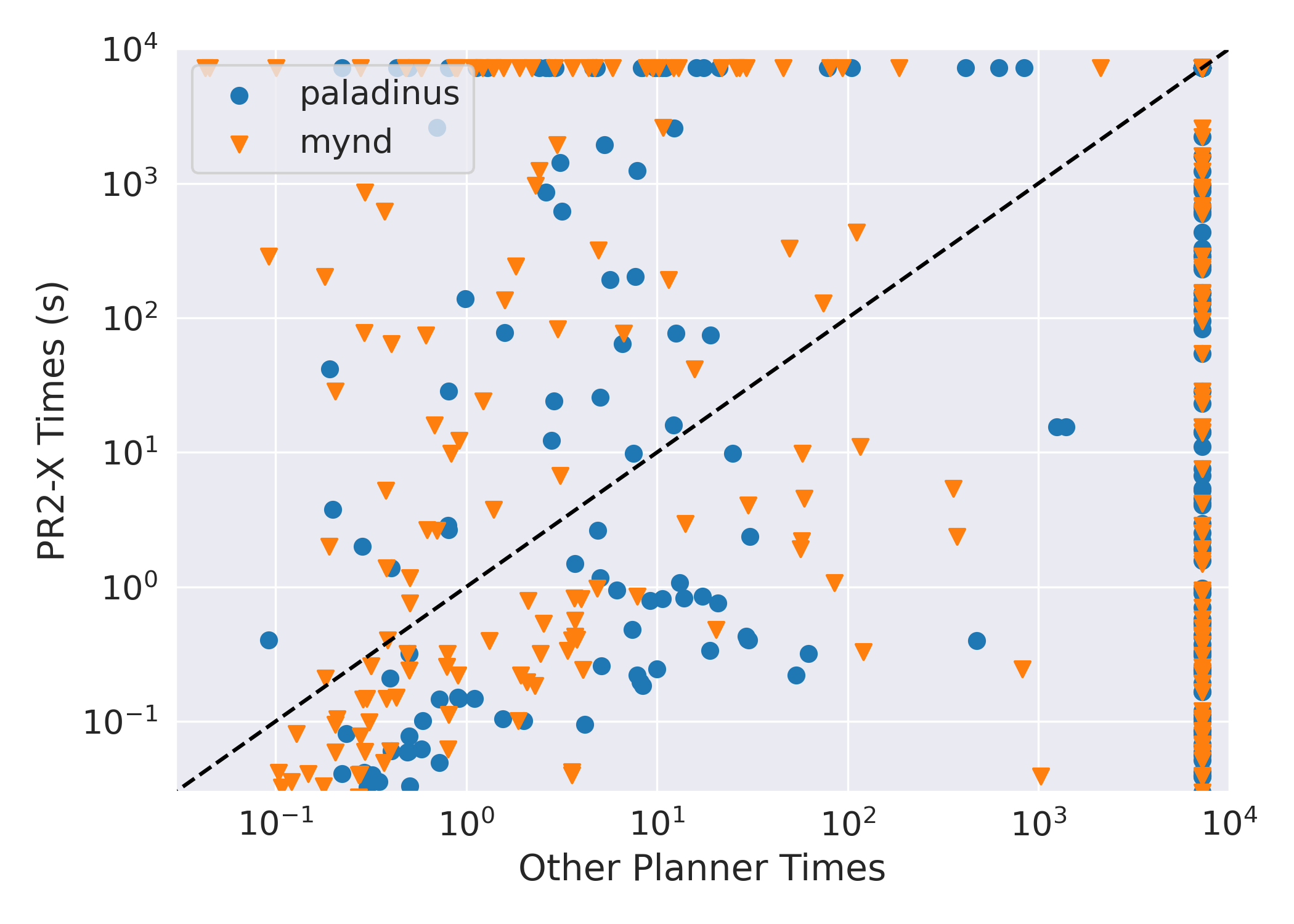}
\caption{Time across all domains}
\label{fig:time}
\end{figure}

\begin{figure}[!tb]
\centering
    \includegraphics[width=1\linewidth]{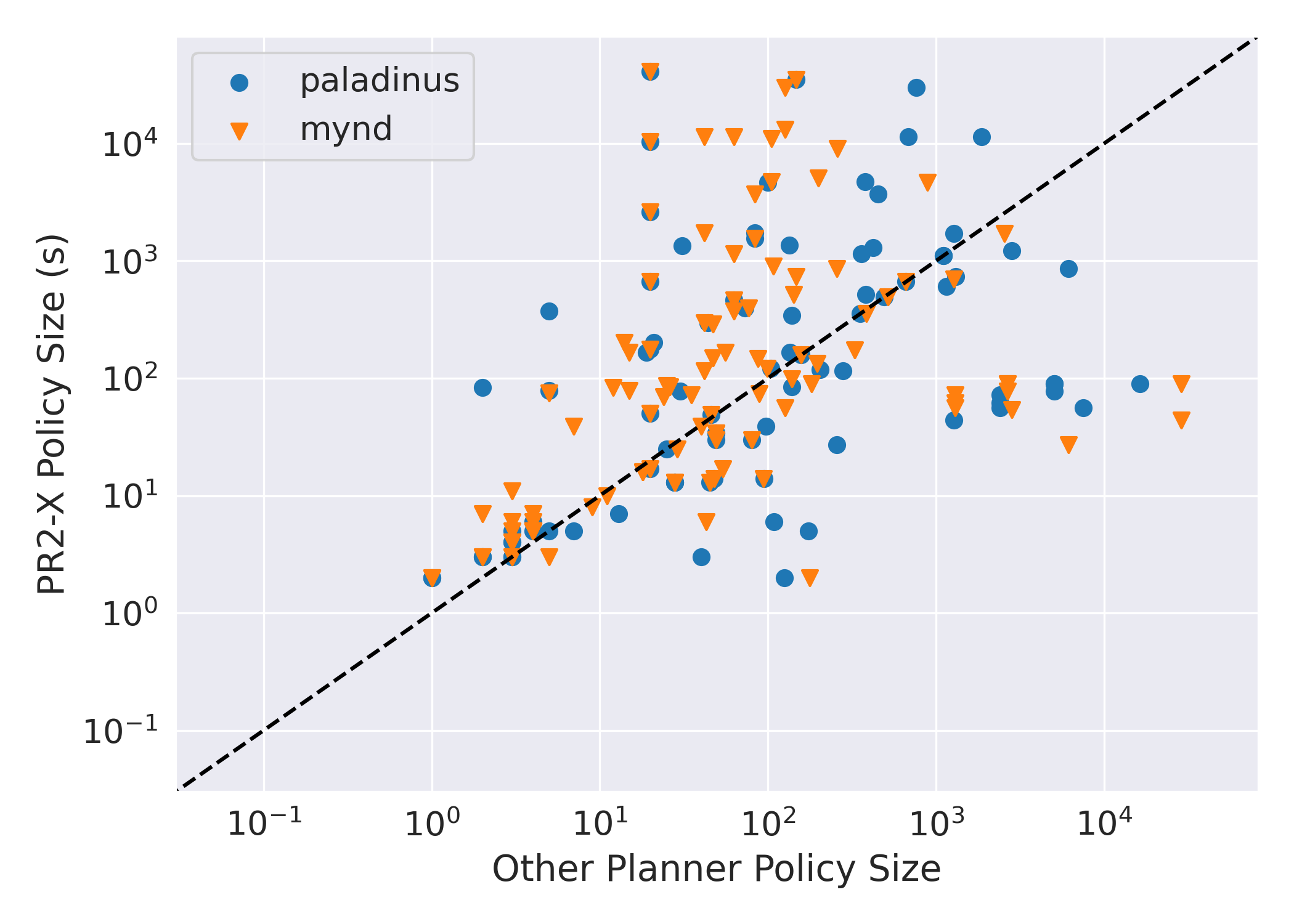}
\caption{Policy size across all domains}
\label{fig:policy}
\end{figure}

\begin{figure}[!tb]
\centering
    \includegraphics[width=1\linewidth]{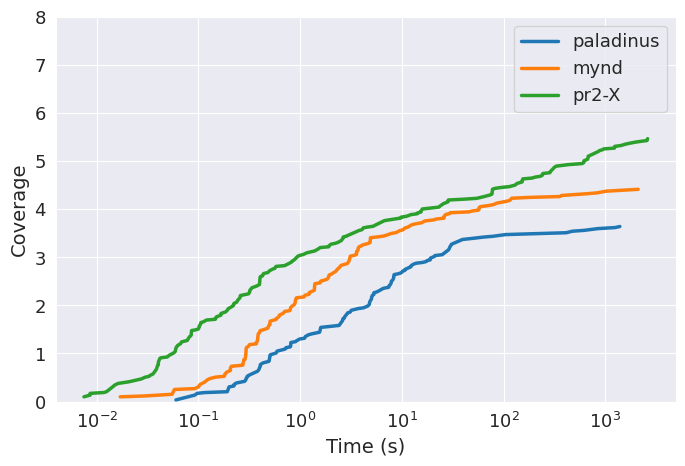}\hfil
\caption{Coverage across all domains}
\label{fig:coverage}
\end{figure}

Figure \ref{fig:time} is the time all instances of all domains take. Here we can see that, overall, there is little correlation between our planner's time and other planners' time, although there are more improvements than not. Many instances were not solved by one planner or another, but most were solved by at least one. Figure \ref{fig:policy} shows a similar trend for the policy size, but there is a more positive skew towards \sys reducing the policy size for domains. Lastly, Figure \ref{fig:coverage} shows the coverage of each planner across all instances as a function of time. This metric is where \sys clearly separates itself from other planners. \sys solves about 1.19 times as many problems as the next-best planner. The next best planner is MyND.

\subsection{Inclusion vs Exclusion of Axioms}

% \cl{Do non axiom version need further justification? We spoke on this before but I want to triple check.}

To motivate interest in planning with both non-determinism and axioms, we built two versions of many of our domains, one with axioms and one without. We then ran the domains using \sys to compare the results. 

Figure \ref{fig:fig8} is the policy size over the 6 domains: Nim, Chomp, Regenerative Chomp, Angel and Devil (Angel), Angel and Devil (Devil), and Hackenbush. One benefit of axioms is the increased expressiveness they offer to domain construction and policy creation. For the large majority of instances, the policy was more succinct when compared against the versions that included axioms. Figure \ref{fig:fig10} is the time analysis between the two versions. We can see a similar pattern. Even without including the instances that did not finish, the majority of instances were faster when axioms were included.

% Table \ref{tab:succinctness} shows another measure of expressiveness. This table compares domain length in terms of lines for an arbitrary instance of each problem. As we can see, when attempting to represent the same problem, the length of the domain can grow significantly.

% \begin{table}[!htb]
% \centering
% \begin{tabular}{||c | c | c |} 
%  \hline
%  Domain & Instance & \# of lines\\
%  \hline
%  Nim Axioms & domain & 176\\
%  Nim & d\_1-1-1 & 286\\
%  \hline
%  Hackenbush Axioms & d-fireowrks & 100\\
%  Hackenbush & d-fireowrks & 158 \\
%  \hline
%  Chomp Axioms & d-3-6 & 118\\
%  Chomp & d-3-6 & 108\\
%  \hline
%  Regenerative Chomp Axioms & d-5-8 & 124\\
%  Regenerative Chomp & d-5-8 & 142\\
%  \hline
%  Angel Devil (Angel) Axioms & d-6-6-3 & 130\\
%  Angel Devil (Angel) & d-6-6-3 & 146\\
%  \hline
%  Angel Devil (Devil) Axioms & d-2-3 & 134\\
%  Angel Devil (Angel) & d-2-3 & 134\\
%  \hline
% \end{tabular} 
% \caption{Domain succinctness when comparing axiom domains against non axiom domains}
% \label{tab:succinctness}
% \end{table}

The last metric we measure is coverage. Figure \ref{fig:fig9} shows the number of instances solved when comparing these domains. The axiom domains had significant improvement, with a significant number being solved in comparison.

\section{Related Works}

To our knowledge, a domain that includes both axioms and non-determinism has been considered only once in the literature. \citeauthor{Giacomo_Favorito_Fuggitti_2022} attempt to reduce goals written in pure-past LTL for a planning domain into a classical planning by compiling it down \cite{Giacomo_Favorito_Fuggitti_2022}. They do this in both deterministic and non-deterministic domains, and in one implementation of their compilation, they use axioms to more elegantly model the compilation. They use MyND to solve these problems because it can handle this formalism, and they find that it can compete with other state-of-the-art planners. We use a subset of this data in our evaluation.

Aside from designing domains that explicitly include axioms, some work has been done to process existing domains to include axioms, in the hope that this improves planner performance. \citet{Miura_Fukunaga_2017} proposes a methodology which takes planning domains and extracts two different classes of axioms. These2 axioms, when applied in the domains, yielded better domains, improving planner performance in terms of coverage and time-to-solution.

The work most closely related to ours is on shielded FOND. \citeauthor{Bonassi_Giacomo_Gerevini_Scala} have worked on an adjacent problem to the one we present here \cite{Bonassi_Giacomo_Gerevini_Scala}. We introduce an approximate regression method to determine the minimum conditions required to execute the policy at a given state. \citeauthor{Bonassi_Giacomo_Gerevini_Scala} use regression in a similar vein for FOND problems, using it to determine conditions that would violate one of their shields, which are defined as a temporally extended goal 
\cite{Bonassi_Giacomo_Gerevini_Scala}. Their regression does not reduce to a partial state; rather, full regression.

\section{Conclusion}

We introduce \sys, a new planner that handles a formalism including both non-determinism and axioms. Planners that can handle both features are important because they can enable domains that are more expressive, more representative of real-world conditions, solve more quickly than equivalent domains without these features, and allow for optimizations through compilation to axioms. 

Our planner was able to compete with and outperform Paladinus \cite{Fraga_Pereira_Pereira_Messa_De_Giacomo_2022} and MyND \cite{Mattmüller_Ortlieb_Helmert_Bercher_2010}, two of the only other planners capable of handling this formalism, across the majority of domains we present. While some domains, notably Chomp and Nim, has \sys perform worse, in the majority of domains we have better coverage, better resource usage, slightly better policy size, and slightly better times. 

In addition to the new planner, we also introduce a suite of benchmarks designed to test and explore this new formalism. We introduce seven domains based on games and existing benchmarks, each with a distinct approach to axioms and non-determinism. We also introduce versions without axioms to compare and demonstrate that, when modelling the same problem, they perform worse in nearly every metric. The plans are slower to calculate, less succinct, less expressive, and take more resources. Overall, we highlight a gap in the existing literature and encourage more exploration in this area. Both of these are powerful tools that allow researchers to better design planning problems.

For future work, we hope to improve the results from \sys and generate additional domains to test on. One avenue for achieving this would be to further explore how approximate regression can be calculated, possibly implementing additional variations on the work by \cite{aaar}. Another avenue would be to look into the compilation of axioms. Exploring whether the domain implementation could be post-processed to produce a better version that improves planner performance is an underexplored area in planning.

\bibliography{aaai2027}

% Check whether the conference requires a reproducibility checklist to be included in the paper.
% If so, you can uncomment the following line and ajust the path to include it.
% \input{ReproducibilityChecklist.tex}

\end{document}